\newif\ifincludesupp
\ifdefined\ARXIVBUILD\includesupptrue\else\includesuppfalse\fi
\includesupptrue

\documentclass[10pt]{ieeeconf}

\usepackage{bm}
\usepackage{siunitx}
\usepackage{etoolbox}
\robustify\bfseries
\usepackage{booktabs}
\usepackage{multirow}
\usepackage{colortbl}
\usepackage{tabularx}
\usepackage{microtype}
\usepackage{enumitem}
\usepackage[capitalize,nameinlink]{cleveref}
\usepackage{amsmath,amssymb}
\crefname{equation}{}{}
\Crefname{equation}{Equation}{Equations}

\newcounter{figpanel}[figure]

\crefname{figpanel}{Fig.}{Figs.}
\Crefname{figpanel}{Fig.}{Figs.}
\newcommand{\panellabel}[1]{%
  \refstepcounter{figpanel}\label{#1}%
}
\graphicspath{{figures/}}

\newcommand{\RR}{\mathbb{R}}
\newcommand{\ind}{\mathbb{I}}
\newcommand{\knock}{a_{\mathrm{KO}}}
\newcommand{\sd}[1]{\textsubscript{\textcolor{black!75}{\tiny$\pm$#1}}}
\newcommand{\dr}[1]{\textcolor{black!78}{#1}}
\newcommand{\drs}[1]{\textsubscript{\textcolor{black!62}{\tiny$\pm$#1}}}
\newcommand{\subhead}[1]{\vspace{4pt}\noindent\textbf{#1}}
\newcommand{\subtab}[1]{\par\noindent\makebox[\linewidth][l]{\footnotesize\textbf{#1}}\par\vspace{2.5pt}}
\newcommand{\tabnote}[2]{\par\vspace{3pt}\noindent\parbox{#1}{\scriptsize #2}}
\newcommand{\suppref}[2]{\ifincludesupp\hyperref[#1]{#2}\else#2\fi}
\newcommand{\mainref}[2]{\hyperref[#1]{#2}}
\newcolumntype{Y}{>{\centering\arraybackslash}X}
\newcolumntype{R}{>{\raggedleft\arraybackslash}X}
\newcolumntype{L}{>{\raggedright\arraybackslash}X}
\title{Diagnosing and Repairing Virtual Adapters\texorpdfstring{\\}{ }in Encoder-Free MLLMs}

\addauthor{Katsuya Ogata}{1}
\addauthor{Yuta Nakashima}{1}
\addaffiliation{1}{The University of Osaka}

\makeatletter
\renewcommand{\ieeeconf@printanonymousauthors}{%
  \begingroup\centering
  {\normalfont\large\itshape Anonymous ICME Submission\par}%
  \endgroup}
\makeatother

\begin{document}

\maketitle

\begin{abstract}
Encoder-free multimodal large language models (MLLMs) process perceptual and language tokens inside one LLM backbone, embedding the perception-to-language interface implicitly across Transformer layers.
When a modality underperforms, task accuracy alone cannot distinguish missing encoding, failed cross-modal transfer, and post-transfer underutilization.
Building on prior observations of virtual encoders, we formalize this handoff as a \emph{virtual adapter}. We use linear probes to assess which perceptual cues are decodable from hidden states and causal knockouts to test whether these cues influence predictions.
Our analysis suggests distinct bottlenecks in Gemma-4: a \emph{utilization bottleneck} for vision and a \emph{transfer bottleneck} for non-speech audio.
Guided by this diagnosis, \emph{virtual adapter repair} introduces trainable parameters totaling less than 0.003\% of the backbone parameter count while preserving non-target outputs bit-for-bit, more than doubling average sound recognition on Gemma-4 and consistently improving zero-shot visual reasoning across backbones.
Post-repair analyses are consistent with improved transfer of acoustic cues and more effective use of visual cues.
\end{abstract}

\section{Introduction}
\label{sec:intro}

Answering questions about images or sounds requires a multimodal large language model (MLLM) to encode perceptual cues, transfer them to the language stream, and draw on them during generation.
Conventional MLLMs use a dedicated encoder to extract these cues and a modality adapter to map them into the language model's input space (\cref{fig:overview:explicit-adapter}).
This modular design allows the adapter to be tuned independently while keeping the language model frozen.
To avoid the memory and latency costs of separate encoders, \emph{encoder-free} MLLMs feed image patches or acoustic frames directly into the same Transformer backbone that processes language tokens~\cite{neo2026,sensenova2026,gemma4}.
Recent work has identified \emph{virtual encoders} in the early-to-middle layers of such models and localized a readout boundary near layer 23 in Gemma-4, with a weaker effect for audio than for vision~\cite{ogata2026virtual}.

\begin{figure}[t]
  \centering
  \includegraphics[width=\columnwidth]{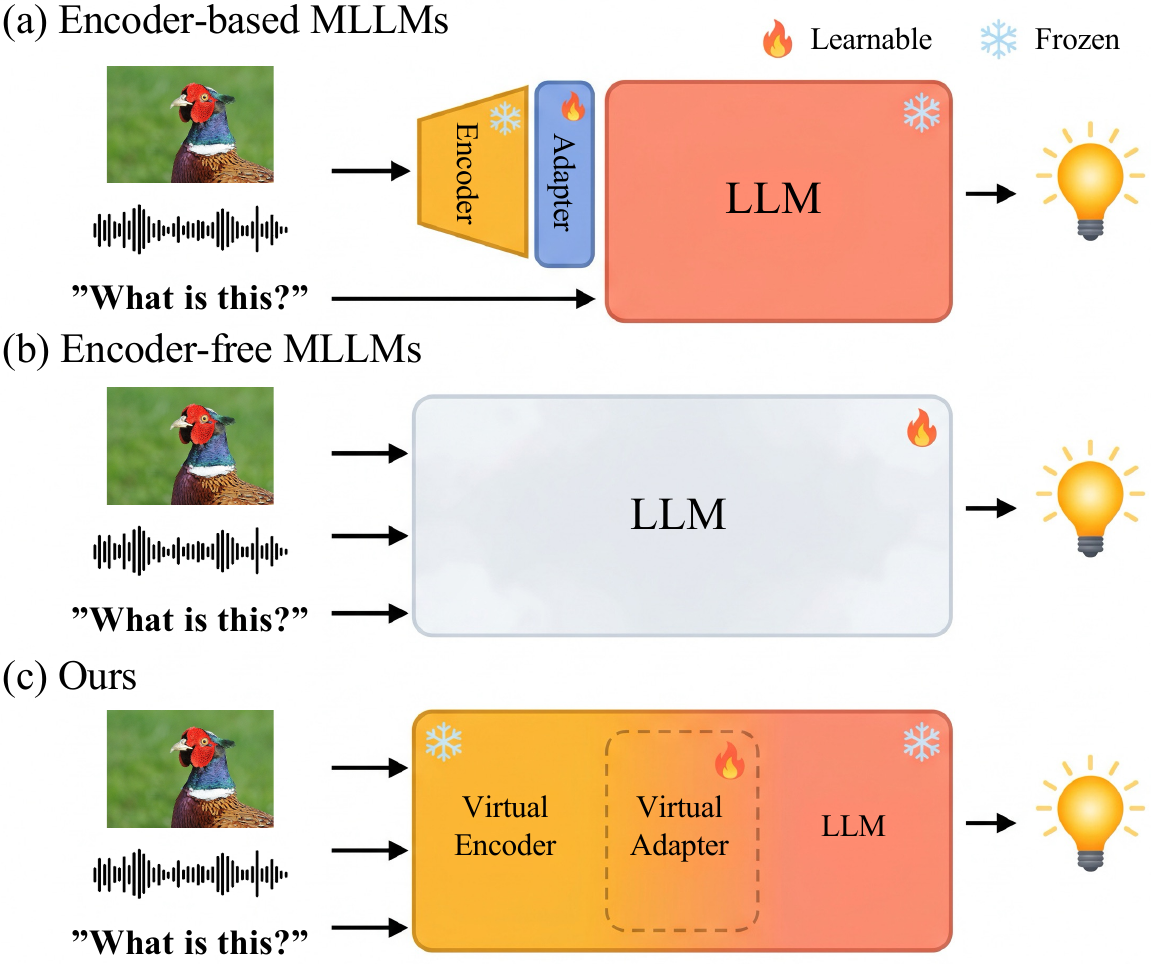}
  \caption{Adaptation strategies for MLLMs. (a)~Explicit adapter tuning in encoder-based models. (b)~Shared-weight tuning in encoder-free models. (c)~Our diagnosis-guided virtual adapter repair with bitwise preservation of non-target outputs ($\Delta \equiv 0$).}
  \label{fig:overview}
  \panellabel{fig:overview:explicit-adapter}
  \panellabel{fig:overview:shared-weights}
  \panellabel{fig:overview:repair}
\end{figure}

Locating this boundary leaves open how effectively perceptual cues reach the language stream and how fully the model uses them once they arrive.
We investigate both questions by characterizing the interface between perceptual and language tokens, which we call the \emph{virtual adapter} (\cref{fig:overview:shared-weights}).
Characterizing this interface could help explain why a model underperforms on a given modality.
Task accuracy alone cannot distinguish among inadequate encoding, ineffective transfer, and underutilization of transferred cues.

This distinction has direct implications for adaptation.
A transfer bottleneck calls for improving how perceptual tokens convey information to the language stream, whereas a utilization bottleneck calls for improving how language tokens use the information they receive.
Standard LoRA~\cite{hu2022lora}, however, updates the shared backbone without conditioning on the target modality and can thus alter predictions even when that modality is absent~\cite{zhang2024wings}.
The challenge, then, is to alleviate the identified bottleneck while preserving predictions on such inputs.

\begin{figure*}[t]
  \centering
  \includegraphics[width=0.96\textwidth]{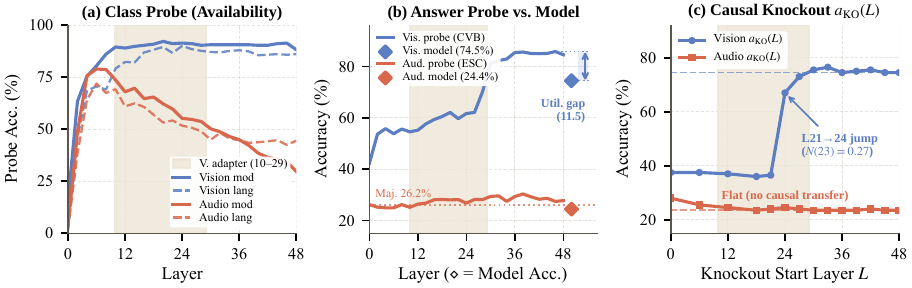}
  \vspace{-0.9em}
  \caption{Unified frozen-model diagnosis of Gemma-4-12B-it~\cite{gemma4} (base). (a)~Class probes show strong sender encoding in early-to-middle layers for both vision (RESISC45) and audio (ESC-50). (b)~Answer probes diverge at the receiver: item-weighted CV-Bench probe peaks reach 86.0\% vs.\ 74.5\% model accuracy (raw gap $\Delta_{\mathrm{raw}}\!=\!11.5$), while ESC-50 stays near the 26.2\% majority baseline. (c)~Cumulative knockout accuracy $\knock(L)$ localizes the visual virtual adapter to layers 10--29 (sharp L21$\to$24 jump, $N(23)\!=\!0.27$), whereas ESC-50 accuracy remains near chance across knockout depths.}
  \label{fig:diag}
  \panellabel{fig:diag:class}
  \panellabel{fig:diag:answer}
  \panellabel{fig:diag:knockout}
  \vspace{-0.4em}
\end{figure*}

We use linear probes~\cite{alain2017probing} to identify where perceptual cues are decodable from hidden states and causal knockouts~\cite{kaduri2025whats} to assess where these cues influence answers (\cref{sec:diagnosis}).
In Gemma-4, we find that early layers encode both visual and non-speech audio cues, yet the two modalities exhibit distinct bottlenecks.
For non-speech audio, we detect little transfer to the language stream (a \emph{transfer bottleneck}).
For vision, we identify a virtual adapter in the middle layers, yet the model underuses the visual cues that reach the language stream (a \emph{utilization bottleneck}).

We use this diagnosis to guide \emph{virtual adapter repair} (\cref{sec:method}, \cref{fig:overview:repair}).
For audio, we first apply a low-rank update to perceptual tokens (\emph{Send}).
We then repeat the diagnosis to identify the newly active readout layer, where we adapt the contribution of acoustic cues to language token representations (\emph{Recv}).
For vision, we apply Recv alone after the virtual adapter.
We bypass both modules when the target modality is absent, preserving outputs bit-for-bit.

The trainable modules account for less than 0.003\% of the backbone parameter count.
On Gemma-4, repair more than doubles average accuracy on three unseen sound recognition benchmarks (20.6\% to 42.7\%).
On visual reasoning tasks, it improves average accuracy across three backbones by 2.4--11.7 percentage points (\cref{tab:vision}).
The changes observed after adaptation are consistent with improved acoustic transfer and more effective use of visual cues.

\section{Diagnosing Cross-Modal Bottlenecks}
\label{sec:diagnosis}

We define a \emph{virtual adapter} as the interface through which task-relevant information passes from perceptual tokens $\mathcal{M}$ to language tokens $\mathcal{L}$ within an encoder-free MLLM.
To characterize this interface, we use linear probes to examine where perceptual information is decodable from hidden states (\cref{sec:avail}) and causal interventions to determine where it contributes to the model's predictions (\cref{sec:causal}).

Unless otherwise specified, we conduct our analysis on \textbf{Gemma-4-12B-it}~\cite{gemma4}, which supports both vision and audio within a single backbone.
We assess perceptual encoding through image classification on RESISC45~\cite{cheng2017resisc45} and sound classification on ESC-50~\cite{piczak2015esc50}.
For question answering (QA), we use CV-Bench~\cite{tong2024cambrian} and BLINK~\cite{fu2024blink} for vision, and ESC-50 4-way and SonicBench~\cite{sun2026sonicbench} for audio.

\subsection{Decodability of Perceptual Information}
\label{sec:avail}

We train two types of $L_2$-regularized logistic regression probes~\cite{alain2017probing} at every second layer of the frozen backbone.

\noindent\textbf{Class probe.}
To determine where class information becomes decodable, we predict the perceptual class under a question-free prompt~\cite{ogata2026virtual}.
We train separate probes on the mean-pooled perceptual tokens and on the final language token.

\noindent\textbf{Answer probe.}
Class information alone may be insufficient to answer a specific question.
We therefore predict the correct answer choice from the hidden state at the answer position and evaluate the probe using five-fold cross-validation.

\noindent\textbf{Utilization gap.}
Let $a_{\mathrm{M}}$ denote model accuracy and $a_{\mathrm{P}}$ the peak accuracy of the answer probe across layers.
A positive raw gap $\Delta_{\mathrm{raw}} = a_{\mathrm{P}} - a_{\mathrm{M}}$ suggests that the model may underuse information encoded in the language stream.
To account for textual cues in visual QA, we also measure the peak probe accuracy $a_{\mathrm{B}}$ on blank (uniform gray) images.
The blank-adjusted gap measures how far $a_{\mathrm{P}}$ exceeds both baselines:
\begin{equation}
  \Delta_{\mathrm{img}} = \max\{0,\, a_{\mathrm{P}} - \max(a_{\mathrm{M}}, a_{\mathrm{B}})\}.
  \label{eq:blankgap}
\end{equation}
For CV-Bench, we compute peaks and gaps per subtask and report item-weighted averages.

\noindent\textbf{Finding 1: Early perceptual encoding.}
Class probe accuracy on perceptual tokens rises rapidly in the early-to-middle layers, reaching approximately 90\% for vision and 79\% for audio (\cref{fig:diag:class}).
On the language side, visual class information begins to emerge around layer 10.

\noindent\textbf{Finding 2: Divergent answer probe accuracy.}
On CV-Bench, the answer probe reaches 86.0\% accuracy, exceeding the model's 74.5\% by 11.5 percentage points (\cref{fig:diag:answer}).
The blank-adjusted gap remains 8.1 points.
In contrast, audio answer probe accuracy remains near chance on ESC-50 and declines sharply with depth on the SonicBench brightness task.
We also observe positive blank-adjusted gaps on CV-Bench for NEO1.5-9B~\cite{neo2026} and SenseNova-U1.5~\cite{sensenova2026} (\suppref{sec:supp-blank}{Supplementary Section~S1}).

\subsection{Causal Contribution of Perceptual Information}
\label{sec:causal}

Decodability alone does not establish whether perceptual cues influence the model's answers.
We therefore adapt attention knockout analysis~\cite{kaduri2025whats} using a uniform gray image or silence as the corrupted input.

\noindent\textbf{Cumulative knockout.}
We replace perceptual token states at every layer $l \ge L$ with their counterparts from the corrupted input and denote the resulting QA accuracy by $\knock(L)$.
If the language stream already contains the cues needed to answer the question before layer $L$, this intervention should have little effect.
The depth at which $\knock(L)$ recovers to the clean baseline $a_{\mathrm{M}}$ thus indicates where transfer is largely complete.

\noindent\textbf{Per-layer contribution.}
We perturb perceptual-to-language attention only at layer $l$ and measure how much the correct answer's logit margin over the mean logit of incorrect choices decreases.
To obtain $N(l)$, we normalize the mean drop over 200 items by the drop from corrupting the entire modality, using the unnormalized drop when the denominator approaches zero (\suppref{sec:supp-blank}{Supplementary Section~S1}).

\noindent\textbf{Finding 3: Localized visual transfer and limited audio transfer.}
Visual QA accuracy under cumulative knockout surges as $L$ increases from 21 to 24 and plateaus by layer 29 (\cref{fig:diag:knockout}).
Across layers 14--29, $N(l)$ is positive. Perturbing layer 23 alone yields 27\% of the margin drop caused by replacing the image with a gray one ($N(23)=0.27$).
On ESC-50, accuracy remains near chance across all knockout depths.

\subsection{Discussion}
\label{sec:matrix}

\noindent\textbf{Virtual adapter localization.}
On Gemma-4, visual class information becomes decodable in the language stream around layer 10 (Finding~1), and $\knock(L)$ plateaus by layer 29 (Finding~3).
We interpret this interval as the visual virtual adapter.
Positive $N(l)$ values identify contributing layers, while the steepest rise in $\knock(L)$ suggests that the primary readout occurs at layers 21--24.
We find similar bands in NEO1.5-9B (layers 19--27, peak at 21), NEO1.5-2B (21--30, peaks at 23 and 25), and SenseNova-U1.5 (21--30, peak at 21).

\noindent\textbf{Transfer bottleneck.}
On ESC-50, class information is readily decodable from perceptual tokens (Finding~1), yet both answer probe accuracy and $\knock(L)$ remain near chance (Findings~2 and~3).
The near-chance baseline limits our ability to detect further losses under knockout. Taken together, the probe results suggest that acoustic cues may be poorly transferred to the language stream, motivating an intervention on the sender side.

\noindent\textbf{Utilization bottleneck.}
For vision, the knockout results indicate that transferred cues influence predictions (Finding~3).
Yet the positive blank-adjusted gap $\Delta_{\mathrm{img}}$ (Finding~2) suggests that the model exploits these cues only partially.
This motivates adapting the receiver to make better use of information already in the language stream.

\section{Virtual Adapter Repair}
\label{sec:method}

The findings in \cref{sec:diagnosis} motivate two hypotheses about where to intervene.
We investigate them through \emph{virtual adapter repair}, which applies low-rank updates to a frozen backbone only when tokens of the target modality $\mathcal{M}$ are present.

\subsection{Sender-Side Transfer Repair}
\label{sec:send}

We hypothesize that adapting perceptual representations before readout can facilitate transfer to the language stream.
If encoded cues are poorly aligned with the downstream readout, a sender-side update should make them more accessible to language tokens.
To accommodate differences in feature scale, \textbf{Send} standardizes each perceptual state $h_t \in \RR^d$ using the training-set mean $\mu \in \mathbb{R}^d$ and per-channel standard deviation $s \in \mathbb{R}^d$, applies a low-rank update, and restores the original scale:
\begin{equation}
  h'_t = h_t + \ind[t \in \mathcal{M}]\,\mathrm{diag}(s)\,B A\,\mathrm{diag}^{-1}(s)(h_t - \mu),
  \label{eq:send}
\end{equation}
where $A \in \RR^{r \times d}$ and $B \in \RR^{d \times r}$ are trainable, and $\ind[t \in \mathcal{M}]$ restricts the update to target tokens.
Subsequent computations use the adapted hidden state $h'_t$ in place of $h_t$.
Initializing $B$ to zero makes the module an identity map (\suppref{sec:supp-scale}{Supplementary Section~S2}).

\subsection{Receiver-Side Utilization Repair}
\label{sec:recv}

When perceptual cues already reach the language stream, we hypothesize that adapting the receiver can improve their use with little change in peak answer probe accuracy.
We implement this intervention with \textbf{Recv}, which isolates the contribution $z_i$ of target tokens to the attention output $o_i$ at language position $i \in \mathcal{L}$ using the original attention weights without renormalization:
\begin{equation}
\begin{aligned}
  z_i &= W_O\,\mathrm{Concat}_h\Big(\sum_{j \in \mathcal{M}} a_{ij}^h v_j^h\Big) \\
  o'_i &= o_i + \ind[i \in \mathcal{L}]\, B A z_i,
\end{aligned}
  \label{eq:recv}
\end{equation}
where $a_{ij}^h$ and $v_j^h$ denote the attention weight and value vector for head $h$, and $W_O$ is the output projection.
Subsequent computations use $o'_i$ in place of $o_i$.
As in Send, we initialize $B$ to zero. Restricting the sum to $\mathcal{M}$ ensures that the update vanishes when the target modality is absent.

\subsection{Diagnosis-Guided Module Placement}
\label{sec:preserve}

For a utilization bottleneck, we place Recv at or beyond the plateau of $\knock(L)$, after the main peaks of $N(l)$.
On Gemma-4, the plateau begins at layer 29, so we adapt alternate layers from 30 to 44.
For a transfer bottleneck, we first place Send where perceptual cues are already decodable (layers 16 and 19 for audio).
After Send, $\knock(L)$ surges between layers 21 and 24, motivating Recv at layer 23.
The diagnosis identifies candidate regions without uniquely determining layers or ranks.
When $\mathcal{M} = \emptyset$, both modules are bypassed entirely, preserving the exact computation path and bit-for-bit identical outputs ($\Delta \equiv 0$).

\section{Experiments}
\label{sec:exp}

We evaluate whether diagnosis-guided adaptation improves sound recognition and visual reasoning while preserving existing capabilities. We then examine how module placement affects performance and whether changes in cross-modal processing are consistent with the hypotheses in \cref{sec:method}.

\begin{table*}[t]
  \centering
  \caption{Audio benchmarks on Gemma-4-12B-it~\cite{gemma4} trained on FSD50K-derived clips (cross-dataset zero-shot except in-domain FSD50K val, 40k budget, mean over three seeds with subscript SD). Avg.\ averages the four sound-recognition suites (ESC-50, FSD50K, US8K, VocalSound), and Sonic.\ denotes SonicBench~\cite{sun2026sonicbench}. Unconstrained baselines that drift on non-audio inputs are shaded in gray, while \textbf{bold} marks the best bitwise-preserving ($\Delta\!\equiv\!0$) result. All methods fall to chance (23.9--25.0\%) under mismatched-audio \texttt{swap} controls.}
  \label{tab:audio}
  \setlength{\tabcolsep}{2.2pt}
  \renewcommand{\arraystretch}{1.02}
  \scriptsize
  \begin{tabularx}{\textwidth}{@{}llYYYYYYYYYc@{}}
    \toprule
    Method & Target Scope & Params & ESC-50 & FSD50K & US8K & Vocal. & Avg. & Sonic. & MMAU & MMAR & Pres. \\
    \midrule
    Base & -- & -- & 24.4 & 26.3 & 11.6 & 25.7 & 22.0 & 49.7 & 67.3 & 54.8 & -- \\
    \rowcolor{black!6}\dr{Full FT} & \dr{All weights} & \dr{12B} & \dr{79.7}\drs{1.5} & \dr{80.6}\drs{1.6} & \dr{45.8}\drs{4.2} & \dr{50.6}\drs{3.1} & \dr{64.2}\drs{1.8} & \dr{61.2}\drs{1.6} & \dr{58.5}\drs{0.7} & \dr{45.9}\drs{1.0} & \dr{Drift} \\
    \rowcolor{black!6}\dr{All-Layer LoRA} & \dr{All layers} & \dr{66M} & \dr{36.1}\drs{16.7} & \dr{40.7}\drs{21.6} & \dr{17.2}\drs{8.1} & \dr{23.9}\drs{10.2} & \dr{29.5}\drs{14.2} & \dr{50.0}\drs{1.0} & \dr{55.1}\drs{12.1} & \dr{39.6}\drs{8.6} & \dr{Drift} \\
    \rowcolor{black!6}\dr{LoRA} & \dr{Local \texttt{o\_proj}} & \dr{254k} & \dr{57.8}\drs{2.3} & \dr{63.5}\drs{2.0} & \dr{22.9}\drs{3.0} & \dr{29.5}\drs{1.6} & \dr{43.4}\drs{0.3} & \dr{50.1}\drs{0.1} & \dr{67.9}\drs{0.3} & \dr{54.2}\drs{0.3} & \dr{Drift} \\
    \midrule
    Gated LoRA & Audio \texttt{o\_proj} & 254k & 46.5\sd{0.7} & 53.8\sd{1.2} & 26.1\sd{0.5} & 25.8\sd{1.1} & 38.1\sd{0.1} & 50.0\sd{0.3} & 66.8\sd{0.4} & 53.4\sd{1.0} & Bitwise \\
    Recv & Receiver (Lang.) & 246k & 48.7\sd{0.7} & 56.6\sd{0.5} & 21.2\sd{0.9} & 24.9\sd{0.2} & 37.8\sd{0.1} & 49.4\sd{0.2} & 66.9\sd{0.6} & \textbf{54.4}\sd{0.4} & Bitwise \\
    Send & Sender (Audio) & 246k & 57.0\sd{2.7} & 63.9\sd{2.0} & 28.8\sd{0.4} & 24.2\sd{4.8} & 43.5\sd{2.2} & 51.8\sd{0.8} & \textbf{68.5}\sd{0.5} & 53.2\sd{0.6} & Bitwise \\
    \textbf{Send+Recv} & \textbf{Audio $\to$ Lang.} & \textbf{307k} & \textbf{64.9}\sd{2.6} & \textbf{68.6}\sd{0.9} & \textbf{31.5}\sd{2.0} & \textbf{31.8}\sd{2.7} & \textbf{49.2}\sd{1.8} & \textbf{51.9}\sd{1.0} & \textbf{68.5}\sd{1.3} & 53.1\sd{0.5} & \textbf{Bitwise} \\
    \bottomrule
  \end{tabularx}
  \vspace{-0.4em}
\end{table*}

\begin{table*}[t]
  \centering
  \caption{Cross-model zero-shot vision generalization across three encoder-free MLLMs (A-OKVQA 8k, mean over three seeds with subscript SD). Local methods adapt eight selected layers at or beyond the adapter exit ($r\!=\!1$, stride-2 on Gemma-4 and NEO1.5-9B, and contiguous on SenseNova-U1.5). Unconstrained baselines that drift on non-visual inputs are shaded in gray, while \textbf{bold} marks the best bitwise-preserving ($\Delta\!\equiv\!0$) result.}
  \label{tab:vision}
  \setlength{\tabcolsep}{3.5pt}
  \renewcommand{\arraystretch}{1.01}
  \scriptsize
  \begin{tabularx}{\textwidth}{@{}llYYYYYYc@{}}
    \toprule
    Model (Adapted Layer Range) & Method (Params) & BLINK & CV-Bench & MMStar & RWQA & MMMU-Pro & Avg. & Pres. \\
    \midrule
     & Base & 55.8 & 74.5 & 41.3 & 51.6 & 35.5 & 51.7 & -- \\
    \rowcolor{black!6}\cellcolor{white} & \dr{Full FT (12B)} & \dr{58.7}\drs{1.4} & \dr{82.6}\drs{0.5} & \dr{62.0}\drs{2.1} & \dr{69.2}\drs{0.5} & \dr{39.9}\drs{1.0} & \dr{62.5}\drs{0.36} & \dr{Drift} \\
    \rowcolor{black!6}\cellcolor{white} & \dr{All-Layer LoRA (66M)} & \dr{48.6}\drs{8.3} & \dr{68.5}\drs{18.9} & \dr{47.6}\drs{18.9} & \dr{58.0}\drs{17.4} & \dr{31.4}\drs{13.1} & \dr{50.8}\drs{15.3} & \dr{Drift} \\
    \rowcolor{black!6}\cellcolor{white} & \dr{Post8 LoRA (63k)} & \dr{60.3}\drs{0.3} & \dr{82.0}\drs{0.6} & \dr{61.2}\drs{0.2} & \dr{70.9}\drs{0.9} & \dr{40.8}\drs{0.1} & \dr{63.0}\drs{0.12} & \dr{Drift} \\
     & Gated LoRA (63k) & \textbf{60.3}\sd{0.4} & 81.8\sd{0.3} & 57.6\sd{0.3} & 66.8\sd{0.8} & 38.9\sd{0.6} & 61.1\sd{0.41} & Bitwise \\
    \multirow{-6}{*}{Gemma-4-12B~\cite{gemma4} (30--44)} & \textbf{Recv (receiver, 61k)} & 60.1\sd{0.3} & \textbf{82.1}\sd{0.5} & \textbf{61.6}\sd{0.9} & \textbf{71.9}\sd{0.4} & \textbf{41.1}\sd{0.2} & \textbf{63.4}\sd{0.24} & \textbf{Bitwise} \\
    \midrule
     & Base & 58.3 & 80.9 & 62.5 & 59.3 & 35.5 & 59.3 & -- \\
    \rowcolor{black!6}\cellcolor{white} & \dr{Full FT (10B)} & \dr{59.8}\drs{0.9} & \dr{80.9}\drs{0.5} & \dr{65.0}\drs{0.5} & \dr{66.0}\drs{1.8} & \dr{41.6}\drs{0.4} & \dr{62.7}\drs{0.20} & \dr{Drift} \\
    \rowcolor{black!6}\cellcolor{white} & \dr{All-Layer LoRA (51M)} & \dr{60.6}\drs{0.6} & \dr{81.8}\drs{0.2} & \dr{65.4}\drs{0.2} & \dr{65.5}\drs{0.9} & \dr{41.9}\drs{0.6} & \dr{63.0}\drs{0.27} & \dr{Drift} \\
    \rowcolor{black!6}\cellcolor{white} & \dr{Post8 LoRA (66k)} & \dr{60.6}\drs{0.2} & \dr{81.9}\drs{0.1} & \dr{64.8}\drs{0.1} & \dr{64.5}\drs{0.2} & \dr{38.6}\drs{0.2} & \dr{62.1}\drs{0.07} & \dr{Drift} \\
     & Gated LoRA (66k) & 59.3\sd{0.1} & 81.5\sd{0.1} & 63.5\sd{0.1} & 63.3\sd{0.2} & 35.9\sd{0.1} & 60.7\sd{0.09} & Bitwise \\
    \multirow{-6}{*}{NEO1.5-9B~\cite{neo2026} (27--41)} & \textbf{Recv (receiver, 66k)} & \textbf{59.8}\sd{0.4} & \textbf{82.3}\sd{0.2} & \textbf{65.0}\sd{0.3} & \textbf{64.6}\sd{0.8} & \textbf{37.1}\sd{0.2} & \textbf{61.7}\sd{0.23} & \textbf{Bitwise} \\
    \midrule
     & Base & 63.0 & 79.5 & 53.4 & 47.0 & 26.2 & 53.8 & -- \\
    \rowcolor{black!6}\cellcolor{white} & \dr{Full FT (9.4B)} & \dr{66.6}\drs{0.5} & \dr{83.0}\drs{0.3} & \dr{65.0}\drs{0.9} & \dr{71.7}\drs{2.2} & \dr{37.6}\drs{0.6} & \dr{64.8}\drs{0.58} & \dr{Drift} \\
    \rowcolor{black!6}\cellcolor{white} & \dr{All-Layer LoRA (51M)} & \dr{68.0}\drs{0.1} & \dr{84.4}\drs{0.2} & \dr{66.8}\drs{0.5} & \dr{73.9}\drs{0.6} & \dr{40.3}\drs{0.5} & \dr{66.7}\drs{0.17} & \dr{Drift} \\
    \rowcolor{black!6}\cellcolor{white} & \dr{Post8 LoRA (66k)} & \dr{68.9}\drs{0.5} & \dr{84.5}\drs{0.3} & \dr{59.8}\drs{0.7} & \dr{55.3}\drs{0.6} & \dr{39.8}\drs{1.2} & \dr{61.7}\drs{0.19} & \dr{Drift} \\
     & Gated LoRA (66k) & \textbf{68.5}\sd{0.1} & \textbf{83.7}\sd{0.2} & \textbf{58.1}\sd{0.4} & 57.9\sd{0.8} & 29.7\sd{0.8} & 59.6\sd{0.37} & Bitwise \\
    \multirow{-6}{*}{SenseNova-U1.5~\cite{sensenova2026} (31--38)} & \textbf{Recv (receiver, 66k)} & 68.0\sd{0.2} & 83.3\sd{0.1} & 56.8\sd{0.5} & \textbf{59.1}\sd{0.7} & \textbf{32.6}\sd{0.5} & \textbf{60.0}\sd{0.08} & \textbf{Bitwise} \\
    \bottomrule
  \end{tabularx}
\end{table*}

\subsection{Experimental Setup}
\label{sec:setup}

\textbf{Models.}
We evaluate both modalities on Gemma-4-12B-it~\cite{gemma4}.
For vision, we also evaluate NEO1.5-9B-SFT~\cite{neo2026} and SenseNova-U1.5-8B-MoT~\cite{sensenova2026}, with an additional experiment on NEO1.5-2B-SFT~\cite{neo2026} to assess generalization across model sizes.

\noindent\textbf{Training and Placement.}
For audio, we train on 40k clips drawn primarily from FSD50K~\cite{fonseca2022fsd50k}.
We combine multiple-choice cross-entropy with speech-token KL regularization to mitigate degradation in automatic speech recognition (ASR).
We use rank-16 Send modules and a rank-8 Recv module at the layers specified in \cref{sec:preserve}.
For vision, we train on 8k A-OKVQA examples~\cite{schwenk2022aokvqa} using rank-1 Recv modules at or beyond the adapter exit (eight layers for the three main models and two for NEO1.5-2B-SFT).
We train all modules for one epoch (\suppref{sec:supp-scale}{Supplementary Section~S2}).

\noindent\textbf{Benchmarks.}
We measure sound recognition on four-way ESC-50~\cite{piczak2015esc50}, FSD50K validation, UrbanSound8K (US8K)~\cite{salamon2014us8k}, and VocalSound~\cite{gong2022vocalsound}.
SonicBench~\cite{sun2026sonicbench}, MMAU~\cite{sakshi2025mmau}, and MMAR~\cite{ma2025mmar} assess broader audio capabilities.
For vision, we use BLINK~\cite{fu2024blink}, CV-Bench~\cite{tong2024cambrian}, RealWorldQA (RWQA), MMStar~\cite{chen2024mmstar}, and MMMU-Pro~\cite{yue2025mmmupro}.
Here, zero-shot refers to transfer without task-specific training on the evaluation datasets, except for in-domain FSD50K validation.
ESC-50, SonicBench, CV-Bench, and BLINK also inform the diagnostic analysis in \cref{sec:diagnosis}.
We report means over three seeds unless otherwise specified.

\noindent\textbf{Baselines.}
To assess whether adaptation requires updates throughout the backbone, we compare our method with two global baselines, Full FT and All-Layer LoRA~\cite{hu2022lora} ($r=16$).
To assess the contribution of our module design, we compare against LoRA and Gated LoRA applied to the attention output projections (\texttt{o\_proj}) at the same layers with comparable parameter budgets.
Gated LoRA restricts updates to target-modality tokens, whereas Recv uses their contribution to attention to update language tokens.
All audio methods use the same speech-token KL regularization except Full FT, which exceeds single-GPU memory limits with this term (\suppref{sec:supp-scale}{Supplementary Sections~S2} and~\suppref{sec:supp-pres}{S5}).

\subsection{Sound Recognition}
\label{sec:audio_repair}

We first compare sender and receiver adaptation on Gemma-4 (\cref{tab:audio}).
With 246k trainable parameters each, Send and Recv raise mean accuracy across the four sound recognition benchmarks from 22.0\% to 43.5\% and 37.8\%, respectively.
At the same layers, Send outperforms Gated LoRA (38.1\%) and closely matches ungated LoRA (43.4\%).

Repeating the diagnosis after training Send identifies layer 23 as a readout layer.
Adding Recv there raises mean accuracy to 49.2\%, compared with 46.9\% for a higher-rank Send alone at the same budget of 307k parameters (\suppref{sec:supp-abl}{Supplementary Section~S3}).
Across the three unseen datasets, Send+Recv improves mean accuracy from 20.6\% to 42.7\%.

Send+Recv achieves the highest mean sound recognition accuracy among methods that preserve non-audio outputs bit for bit.
Full FT reaches 64.2\% but changes non-audio outputs and reduces MMAU and MMAR accuracy by 8.8 and 8.9 percentage points, respectively.

\subsection{Visual Reasoning}
\label{sec:vision}

On Gemma-4, Recv achieves higher mean accuracy than Send across the five vision benchmarks (63.4\% vs.\ 59.5\%).
The unequal parameter budgets (61k for Recv and 16k for Send) limit this comparison (\suppref{sec:supp-abl}{Supplementary Section~S3}).

Across the three models in \cref{tab:vision}, Recv improves mean accuracy over the base model by 2.4 to 11.7 percentage points and outperforms Gated LoRA on each model.
On NEO1.5-2B-SFT, two Recv modules yield a gain of 2.6 points (\suppref{sec:supp-scale}{Supplementary Section~S2}).

Recv achieves the highest mean accuracy of all methods on Gemma-4.
On NEO1.5-9B and SenseNova-U1.5, Full FT and All-Layer LoRA achieve higher means than Recv but alter predictions on non-visual inputs.

\subsection{Effect of Module Placement}
\label{sec:placement}

On Gemma-4, we vary module depth relative to the diagnosed adapter boundaries. L$l\cdot l'$ denotes a pair of layers $l$ and $l'$.

For vision (\cref{fig:placement:vision}), Recv accuracy dips within the virtual adapter (L17$\cdot$23) and peaks near or beyond its exit (L27$\cdot$30 and L33$\cdot$36).
For audio (\cref{fig:placement:audio}), Send performs best at L16$\cdot$19, before the readout at layers 21--24 identified after training Send. Beyond the adapter, accuracy falls to near chance.

Sensitivity to placement varies across architectures. Visual reasoning accuracy changes little with depth on NEO1.5-9B, whereas SenseNova-U1.5 also benefits from early-layer adaptation (\suppref{sec:supp-abl}{Supplementary Section~S3}).

\begin{figure}[t]
  \centering
  \includegraphics[width=0.93\columnwidth]{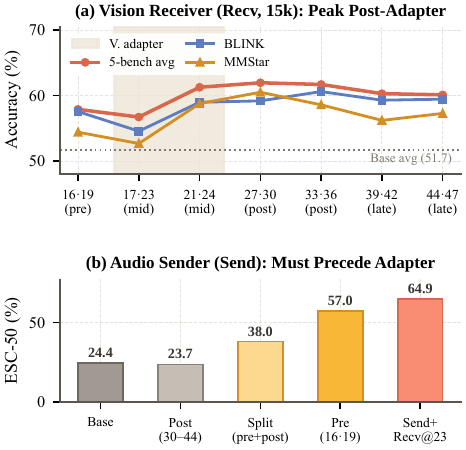}
  \vspace{-0.9em}
  \caption{Effect of layer selection on Gemma-4-12B-it~\cite{gemma4}. Each position denotes a pair of layers. (a)~Mean accuracy across the five vision benchmarks in \cref{tab:vision} with Recv (15k parameters). (b)~ESC-50 accuracy with Send.}
  \label{fig:placement}
  \panellabel{fig:placement:vision}
  \panellabel{fig:placement:audio}
  \vspace{-0.4em}
\end{figure}

\subsection{Behavioral Preservation}
\label{sec:preservation}

We evaluate multilingual ASR on Gemma-4~\cite{gemma4} using 300 FLEURS utterances per language~\cite{conneau2023fleurs} (\cref{tab:pres}).
Speech inputs allow us to distinguish two forms of preservation.

\noindent\textbf{Cross-modal preservation.}
Speech inputs contain no visual tokens and therefore bypass vision-specific Recv modules. ASR outputs remain bitwise identical to those of the base model.
Vision adaptation with Full FT and Post8 LoRA raises the Japanese character error rate (CER) from 17.9\% to 46.9\% and 23.3\%, respectively.

\noindent\textbf{Free-form generation.}
Aggregate accuracy can conceal changes in individual responses.
We therefore compare greedy completions before and after vision adaptation on 250 text-only GSM8K problems (\suppref{tab:supp-pres-extra}{Supplementary Table~S7}).
On NEO1.5-9B and SenseNova-U1.5, Full FT changes accuracy by at most 1.2 percentage points, yet only 10.4\% and 2.4\% of responses, respectively, match the original completions exactly.
Recv preserves every completion on both models.

\noindent\textbf{Within-modality retention.}
Speech and non-speech audio activate the same modules, so audio adaptation can affect ASR.
For Send+Recv, speech-token KL regularization reduces Japanese CER from 50.1\% to 21.7\% (\suppref{sec:supp-pres}{Supplementary Section~S5}).
This remains above the base model's 17.9\%, indicating partial retention.

\begin{table}[t]
  \centering
  \caption{Multilingual FLEURS ASR preservation on Gemma-4~\cite{gemma4} after vision-only (Vis., top) or audio (Aud., bottom) adaptation (lower is better). Unconstrained baselines that drift are shaded in gray. \textbf{Bold} highlights our repair modules and the lowest error per column among bitwise-preserving methods within each adaptation setting.}
  \label{tab:pres}
  \resizebox{\columnwidth}{!}{%
  \setlength{\tabcolsep}{2.8pt}
  \scriptsize
  \begin{tabular}{@{}lcccc@{}}
    \toprule
    FLEURS ASR Preservation & ja$\to$en (/300) & ja CER & en WER & de WER \\
    \midrule
    Base / \textbf{Vis.\ Recv (Bitwise)} & \textbf{14.0} & \textbf{17.9} & \textbf{7.9} & \textbf{12.4} \\
    \rowcolor{black!6}\dr{Vis.\ Full FT (12B, 1s)} & \dr{50.0} & \dr{46.9} & \dr{8.3} & \dr{18.4} \\
    \rowcolor{black!6}\dr{Vis.\ All-Layer LoRA (s0)} & \dr{210} & \dr{200.0} & \dr{46.6} & \dr{63.0} \\
    \rowcolor{black!6}\dr{Vis.\ Post8 LoRA (63k, 1s)} & \dr{19.0} & \dr{23.3} & \dr{8.0} & \dr{10.7} \\
    \midrule
    \rowcolor{black!6}\dr{Aud.\ Full FT ($\text{lr}\!=\!10^{-6}$, 3s)} & \dr{105.3} & \dr{107.7} & \dr{15.3} & \dr{12.6} \\
    \rowcolor{black!6}\dr{Aud.\ All-Layer LoRA (3s)} & \dr{204.0} & \dr{85.8} & \dr{67.2} & \dr{75.0} \\
    Aud.\ LoRA (3s) / Gated LoRA (1s) & 17.0 / 25.0 & 22.9 / 28.1 & 7.0 / \textbf{7.0} & 12.8 / \textbf{10.1} \\
    \textbf{Aud.\ Send+Recv} & \textbf{16.3} & \textbf{21.7} & 7.2 & 11.3 \\
    \bottomrule
  \end{tabular}}
  \vspace{-0.4em}
\end{table}

\subsection{Post-Repair Diagnosis}
\label{sec:rediag}

\begin{figure*}[t]
  \centering
  \includegraphics[width=0.94\textwidth]{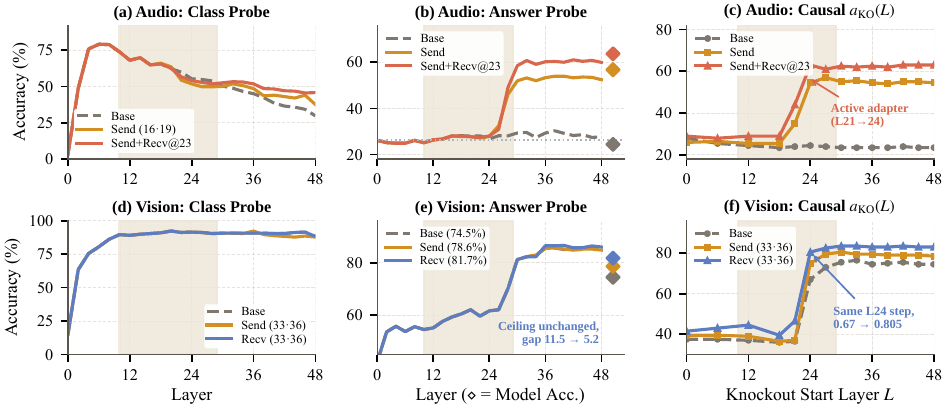}
  \vspace{-0.9em}
  \caption{Post-repair diagnosis on Gemma-4-12B-it~\cite{gemma4} for audio (top, ESC-50) and vision (bottom, RESISC45 and CV-Bench). From left to right, columns show class probe accuracy, answer probe accuracy, and cumulative knockout accuracy. Vision results use Recv at layers 33 and 36.}
  \label{fig:rediag}
  \panellabel{fig:rediag:audio-class}
  \panellabel{fig:rediag:audio-answer}
  \panellabel{fig:rediag:audio-knockout}
  \panellabel{fig:rediag:vision-class}
  \panellabel{fig:rediag:vision-answer}
  \panellabel{fig:rediag:vision-knockout}
  \vspace{-0.5em}
\end{figure*}

We repeat the diagnostics on Gemma-4 after adaptation to assess the hypotheses in \cref{sec:method} (\cref{fig:rediag}).
For vision, we use two Recv modules at layers 33 and 36 instead of the eight in \cref{tab:vision}.
Class probe accuracy remains close to baseline for both modalities (\cref{fig:rediag:audio-class,fig:rediag:vision-class}).

\noindent\textbf{Sender hypothesis.}
If Send facilitates transfer, acoustic cues should become more accessible to language tokens and exert greater influence on predictions.
With Send, ESC-50 answer probe accuracy rises above chance, and $\knock(L)$ surges between layers 21 and 24 (\cref{fig:rediag:audio-answer,fig:rediag:audio-knockout}).
Adding Recv at layer 23 raises answer probe accuracy to 61.1\% and $\knock(24)$ to 63.0\%.
These changes are consistent with improved transfer, although they do not establish why transfer was initially weak.

\noindent\textbf{Receiver hypothesis.}
If Recv improves the use of visual cues already available to language tokens, model accuracy should increase with little change in peak answer probe accuracy.
On CV-Bench, model accuracy rises from 74.5\% to 81.7\%, while peak answer probe accuracy increases from 86.0\% to 87.0\%.
The raw gap $\Delta_{\mathrm{raw}}$ thus narrows from 11.5 to approximately 5 percentage points (\cref{fig:rediag:vision-answer}).
The steepest rise in $\knock(L)$ remains at layers 21--24, while $\knock(24)$ increases from 67.0\% to 80.5\% (\cref{fig:rediag:vision-knockout}).
NEO1.5-9B exhibits a similar pattern (\suppref{sec:supp-rediag}{Supplementary Section~S4}).
These observations are consistent with more effective use of transferred cues, though changes in answer calibration could also contribute.

\noindent\textbf{Source and destination of the update.}
We vary which tokens Recv reads and updates at layers 33 and 36 on Gemma-4 (\suppref{tab:supp-abl}{Supplementary Table~S5}).
Across four benchmarks, updating language tokens yields similar accuracy with visual, language, or all tokens as the source (67.3--67.6\%).
With visual tokens as the source, changing the destination from language to visual tokens lowers mean accuracy from 67.3\% to 66.3\%.
With only two or three seeds per condition, these comparisons are preliminary. They suggest that the destination may matter more than the source. In particular, they provide no evidence that Recv must read directly from visual tokens to improve accuracy.

\section{Limitations}
\label{sec:limitations}

We evaluate audio repair only on Gemma-4. The sensitivity of visual repair to layer selection varies across architectures (\cref{sec:placement}).
Within audio, retaining ASR performance still depends on speech-token KL.

The bypass guarantee applies only when the target modality is absent. With independently trained audio and vision modules active together, sound recognition accuracy reaches 53.6\% when audio precedes the image but falls to 31.2\% in the reverse order (\suppref{sec:supp-compose}{Supplementary Section~S6}). The same pattern holds with audio repair alone (49.9\% vs.\ 31.0\%).

\section{Conclusion}
\label{sec:conclusion}

Linear probes and causal knockouts suggest distinct bottlenecks in Gemma-4: limited transfer for non-speech audio and incomplete utilization of visual cues.
Guided by this diagnosis, virtual adapter repair improves sound recognition and visual reasoning with a trainable parameter budget below 0.003\% of the backbone size, while preserving non-target outputs bit-for-bit.
The ablations and post-repair diagnostics provide preliminary support for our hypotheses that sender-side adaptation facilitates acoustic transfer and receiver-side adaptation improves the use of visual cues.

\bibliographystyle{IEEEtran}
{\def\IEEEbibitemsep{0pt plus .5pt}\footnotesize\bibliography{refs}}

\ifincludesupp
\clearpage
\setcounter{section}{0}
\setcounter{subsection}{0}
\setcounter{table}{0}
\setcounter{figure}{0}
\setcounter{equation}{0}
\renewcommand{\thesection}{S\arabic{section}}
\renewcommand{\thesectiondis}{S\arabic{section}.}
\renewcommand{\thesubsection}{\thesection.\arabic{subsection}}
\renewcommand{\thetable}{S\arabic{table}}
\renewcommand{\thefigure}{S\arabic{figure}}
\renewcommand{\theequation}{S\arabic{equation}}
\renewcommand{\theHsection}{S\arabic{section}}
\renewcommand{\theHsubsection}{S\arabic{section}.\arabic{subsection}}
\renewcommand{\theHtable}{S\arabic{table}}
\renewcommand{\theHfigure}{S\arabic{figure}}
\renewcommand{\theHequation}{S\arabic{equation}}
\raggedbottom
\twocolumn[{%
  \centering
  \vspace{0.5\baselineskip}
  {\huge Supplementary Material:\texorpdfstring{\\}{ }Diagnosing and Repairing Virtual Adapters\texorpdfstring{\\}{ }in Encoder-Free MLLMs\par}
  \vspace{1.2\baselineskip}
}]

This supplementary material provides diagnostic definitions and blank-image controls (\cref{sec:supp-blank}), implementation details and scale verification (\cref{sec:supp-scale}), mechanistic ablations (\cref{sec:supp-abl}), cross-model re-diagnosis (\cref{sec:supp-rediag}), extended preservation and KL ablations (\cref{sec:supp-pres}), and zero-shot audio--vision composition (\cref{sec:supp-compose}). Throughout the tables, unconstrained baselines that drift on non-target inputs are shaded in gray, while \textbf{bold} marks the best bitwise-preserving ($\Delta \equiv 0$) result unless noted otherwise.

\section{Diagnostic Definitions and Blank-Image Adjustment}
\label{sec:supp-blank}

\subhead{Per-layer contribution $N(l)$.}
For a multiple-choice item $x$ with ground-truth index $y^*$ and choice logits $\ell$, we define the logit margin as
$\mathrm{ld}(x) = \ell_{y^*} - \frac{1}{|C|-1}\sum_{c \neq y^*} \ell_c$.
Averaging over the 200-item diagnostic subset yields three quantities: the clean margin ($\overline{\mathrm{ld}}_{\mathrm{clean}}$), the fully corrupted margin ($\overline{\mathrm{ld}}_{\mathrm{corr}}$), and the single-layer edge-knockout margin ($\overline{\mathrm{ld}}_{\mathrm{edge}}(l)$, obtained by corrupting only perceptual states entering layer $l$).
The normalized contribution of layer $l$ is
\begin{equation}
  N(l) = \frac{\overline{\mathrm{ld}}_{\mathrm{clean}} - \overline{\mathrm{ld}}_{\mathrm{edge}}(l)}{\overline{\mathrm{ld}}_{\mathrm{clean}} - \overline{\mathrm{ld}}_{\mathrm{corr}}}.
\end{equation}
When the denominator approaches zero (e.g., on base audio), we inspect the unnormalized margin drop $\overline{\mathrm{ld}}_{\mathrm{clean}} - \overline{\mathrm{ld}}_{\mathrm{edge}}(l)$ directly.

\subhead{Controlling for text-only priors.}
Even when given uniform gray images, linear probes can exploit prompt phrasing---most notably on CV-Bench 2D-Count and 3D-Distance (\cref{tab:supp-blank}).
Crucially, however, the item-weighted blank-adjusted gap $\Delta_{\mathrm{img}}$ remains positive across all three encoder-free backbones, showing that textual priors alone cannot explain the visual utilization gap.
Additional Gemma-4 diagnostic tasks mirror this cross-modal contrast: BLINK shows large visual receiver gaps (e.g., on Visual Similarity and Forensic Detection), whereas ESC-50 audio probes remain near the majority baseline and SonicBench brightness probes decay steeply with depth toward model accuracy.

\begin{table}[t]
  \centering
  \caption{Per-task CV-Bench answer-probe ceilings under real vs.\ blank gray images across three encoder-free MLLMs. Weighted rows report item-weighted micro-averages across 2D-Count ($n\!=\!788$), 2D-Relation ($n\!=\!650$), 3D-Depth ($n\!=\!600$), and 3D-Distance ($n\!=\!600$), matching \mainref{tab:vision}{Table~2} of the main paper.}
  \label{tab:supp-blank}
  \setlength{\tabcolsep}{3.0pt}
  \renewcommand{\arraystretch}{1.12}
  \scriptsize
  \begin{tabularx}{\columnwidth}{llYYYYY}
    \toprule
     & & & \multicolumn{2}{c}{Answer Probe} & \multicolumn{2}{c}{Gap} \\
    \cmidrule(lr){4-5}\cmidrule(lr){6-7}
    Backbone & CV-Bench Task & Acc. & Real & Blank & $\Delta_{\mathrm{raw}}$ & $\Delta_{\mathrm{img}}$ \\
    \midrule
    & 2D-Count    & 68.8 & 73.0 & 69.8 & 4.2  & 3.2  \\
      & 2D-Relation & 81.2 & 94.6 & 60.8 & 13.4 & 13.4 \\
      & 3D-Depth    & 80.3 & 91.3 & 74.3 & 11.0 & 11.0 \\
      & 3D-Distance & 68.7 & 88.3 & 82.5 & 19.7 & 5.8  \\
      \rowcolor{black!5}\cellcolor{white}\multirow{-5}{*}{Gemma-4-12B~\cite{gemma4}}
      & \textbf{Weighted} & \textbf{74.5} & \textbf{86.0} & \textbf{71.5} & \textbf{11.5} & \textbf{8.1} \\
    \midrule
    & 2D-Count    & 65.2 & 69.7 & 70.6 & 4.4  & 0.0  \\
      & 2D-Relation & 86.2 & 96.3 & 62.5 & 10.2 & 10.2 \\
      & 3D-Depth    & 88.0 & 95.3 & 76.2 & 7.3  & 7.3  \\
      & 3D-Distance & 82.7 & 89.7 & 82.8 & 7.0  & 6.8  \\
      \rowcolor{black!5}\cellcolor{white}\multirow{-5}{*}{SenseNova-8B~\cite{sensenova2026}}
      & \textbf{Weighted} & \textbf{79.5} & \textbf{86.6} & \textbf{72.6} & \textbf{7.1} & \textbf{5.7} \\
    \midrule
    & 2D-Count    & 68.4 & 71.4 & 69.4 & 3.0  & 2.0  \\
      & 2D-Relation & 90.6 & 93.2 & 58.8 & 2.6  & 2.6  \\
      & 3D-Depth    & 89.3 & 94.3 & 76.0 & 5.0  & 5.0  \\
      & 3D-Distance & 78.5 & 87.0 & 82.3 & 8.5  & 4.7  \\
      \rowcolor{black!5}\cellcolor{white}\multirow{-5}{*}{NEO1.5-9B~\cite{neo2026}}
      & \textbf{Weighted} & \textbf{80.9} & \textbf{85.6} & \textbf{71.2} & \textbf{4.6} & \textbf{3.4} \\
    \bottomrule
  \end{tabularx}
\end{table}

\section{Implementation Details and Scale Generalization}
\label{sec:supp-scale}

\begin{itemize}[leftmargin=*,itemsep=3pt,topsep=3pt]
  \item \textbf{Local repair and matched baselines.}
  Send, Recv, and same-layer \texttt{o\_proj} LoRA / Gated LoRA train for one epoch with AdamW ($\text{lr}\!=\!10^{-3}$, batch size 16; $r\!=\!16$ for audio and $r\!=\!1$ for vision unless noted otherwise). All local audio baselines share the same speech-token KL objective.
  \item \textbf{Optional Send subspace.}
  Send generalizes to a fixed orthonormal basis $U \in \RR^{d \times k}$ by applying standardization and the low-rank map to $U^\top(h_t - \mu)$ and projecting back via $U$. All main experiments use the full basis ($U\!=\!I, k\!=\!d$).
  \item \textbf{Global baselines.}
  \textbf{All-Layer LoRA}~\cite{hu2022lora} adapts all attention and MLP projections at $r\!=\!16$ (51M--66M params). \textbf{Full FT} uses 8-bit AdamW with dev-tuned learning rates ($10^{-6}$ for Gemma-4 audio, $2\!\times\!10^{-6}$ for Gemma-4 vision, and $10^{-5}$ for NEO1.5, SenseNova-U1.5, and VoRA-7B), omitting the audio KL teacher due to single-GPU memory limits.
  \item \textbf{Layer placements.}
  \cref{tab:supp-config} summarizes the backbone dimensions, diagnosed adapter bands, and adapted layers. In the combined audio model, Send uses rank 16 at layers 16 and 19, while Recv uses rank 8 at layer 23.
\end{itemize}

\subhead{Scale verification on NEO1.5-2B-SFT.}
Diagnosing the smaller 2B model~\cite{neo2026} reveals the same middle-layer virtual adapter (L21--30, $N(23)\!=\!N(25)\!=\!0.24$) and post-adapter depth peak (\cref{tab:supp-scale}).
Consistent with the larger backbones, post-adapter Recv substantially improves over the base model across seeds and matches ungated Post7 LoRA while preserving non-visual outputs bit-for-bit.

\begin{table}[t]
  \centering
  \caption{Backbone specifications, diagnosed adapter bands, and repair placements.}
  \label{tab:supp-config}
  \setlength{\tabcolsep}{3.0pt}
  \renewcommand{\arraystretch}{1.14}
  \scriptsize
  \begin{tabularx}{\columnwidth}{@{}lclXr@{}}
    \toprule
    Backbone & $L / d$ & Band & Adapted Layers & Params \\
    \midrule
    Gemma-4-12B (Aud.)~\cite{gemma4}      & 48 / 3840 & L21--24$^\dagger$ & Send L16,19 + Recv@23 & 307k \\
    Gemma-4-12B (Vis.)~\cite{gemma4}      & 48 / 3840 & L10--29           & Post8: L30--44 (stride 2) & 61k \\
    NEO1.5-9B-SFT~\cite{neo2026}          & 42 / 4096 & L19--27           & Post8: L27--41 (stride 2) & 66k \\
    NEO1.5-2B-SFT~\cite{neo2026}          & 40 / 2048 & L21--30           & Recv: L32,35 (2-layer) & 8k \\
    SenseNova-U1.5~\cite{sensenova2026}   & 42 / 4096 & L21--30           & Post8: L31--38 (und.) & 66k \\
    VoRA-7B~\cite{wang2025vora}           & 28 / 3584 & L14--16           & Post8: L20--27 & 57k \\
    \bottomrule
  \end{tabularx}
  \tabnote{\columnwidth}{$^\dagger$Audio readout band activated at L21--24 after pre-readout Send. SenseNova adapts the understanding branch.}
\end{table}

\begin{table}[t]
  \centering
  \caption{Zero-shot vision results on NEO1.5-2B-SFT~\cite{neo2026} (scale verification, A-OKVQA 8k). Ungated LoRA (gray) drifts on non-visual inputs; \textbf{bold} marks the best bitwise-preserving score per column.}
  \label{tab:supp-scale}
  \setlength{\tabcolsep}{2.6pt}
  \renewcommand{\arraystretch}{1.12}
  \scriptsize
  \begin{tabularx}{\columnwidth}{Lcccccc}
    \toprule
    Method (Layers) & BLINK & CVB & MMStar & RWQA & MMMU-P & Avg. \\
    \midrule
    Base & 50.3 & 75.5 & 55.5 & 58.6 & 25.8 & 53.2 \\
    \midrule
    Recv L8$\cdot$11 (pre)  & 52.6 & 76.2 & 56.2 & 61.2 & 28.2 & 54.9 \\
    Recv L14$\cdot$17 (pre) & 50.4 & 75.9 & 55.7 & 61.4 & 28.1 & 54.3 \\
    Recv L20$\cdot$23 (mid) & 51.9 & 75.5 & 56.1 & 61.7 & 27.6 & 54.6 \\
    Recv L26$\cdot$29 (mid) & 53.2 & 76.5 & 56.3 & 61.4 & 27.9 & 55.1 \\
    \textbf{Recv L32$\cdot$35 (3s)} & \textbf{53.3} & \textbf{76.6} & 56.7 & 63.1 & \textbf{29.5} & 55.8 \\
    Recv L36$\cdot$39 (late) & 53.0 & 76.3 & \textbf{57.7} & 64.3 & 28.3 & 55.9 \\
    \midrule
    Gated LoRA L32$\cdot$35 (3s) & 52.9 & 76.3 & 57.2 & \textbf{64.5} & 29.1 & \textbf{56.0} \\
    \rowcolor{black!6}\dr{LoRA Post7 (ungated)} & \dr{52.6} & \dr{75.9} & \dr{56.6} & \dr{62.6} & \dr{31.2} & \dr{55.8} \\
    \bottomrule
  \end{tabularx}
\end{table}

\section{Mechanistic Ablations: Sweeps, Edges, and Routing}
\label{sec:supp-abl}

\subhead{Audio placement and two-stage repair.}
In the full-depth audio sweep (\cref{tab:supp-sweeps}(a)), adaptation succeeds only near the L21--24 readout boundary: earlier windows diverge or stall, later windows remain at chance, and uniform depth allocation (Uni2) fails entirely.
Moreover, two-stage Send+Recv@23 outperforms both a parameter-matched sender-only control (Send $r\!=\!20$) and a substantially larger two-band LoRA baseline, indicating that the benefit of adding Recv stems from two-stage coordination rather than parameter count alone.

\subhead{Vision placement: OOD generalization vs.\ ID fitting.}
On Gemma-4 (\cref{tab:supp-sweeps}(b)--(c)), post-adapter Recv clearly dominates: pre-adapter updates lag behind, adding Send to Recv brings negligible further gain, and in-adapter updates (L16$\cdot$19) overfit in-distribution A-OKVQA while underperforming on OOD5 and unseen scientific/medical domains (TX3).
Across backbones, depth sensitivity reflects architecture: NEO1.5-9B is relatively flat across depths, whereas SenseNova-U1.5's Mixture-of-Transformers (MoT) architecture benefits further from early-layer updates, underscoring the value of per-model diagnosis.

\subhead{Post-adapter routing and data scaling.}
Varying Recv's read source and write destination (\cref{tab:supp-abl}(a)) shows that reading from text or all tokens matches reading from image tokens, whereas writing back to image tokens (\texttt{M}$\to$\texttt{M}) degrades performance, particularly on MMStar.
This supports updating the language stream as the write destination, without establishing a unique advantage for reading exclusively from visual tokens.
Under low-data budgets (\cref{tab:supp-abl}(b)), Recv maintains a wider lead over Gated LoRA on Gemma-4 at smaller sample sizes. On NEO1.5-9B and SenseNova-U1.5 (not tabulated), both methods remain near baseline at $n\!=\!500$ before diverging at $n\!=\!2000$, where Recv leads on NEO1.5-9B while Gated LoRA slightly edges ahead on SenseNova-U1.5.

\subhead{Audio routing ablation on SonicBench.}
Direct training on SonicBench~\cite{sun2026sonicbench} (Gemma-4, L16$\cdot$19) provides complementary evidence for the sender hypothesis: sender-side Send outperforms both Gated LoRA and Recv across ranks, whereas modifying attention logits ($a_{ij}^h$) alone stays at chance.
Furthermore, on a two-segment order-swap test (\texttt{segswap}, $n\!=\!600$), text-source Recv (\texttt{T}$\to$\texttt{T}) collapses to chance, while audio-source Recv (\texttt{M}$\to$\texttt{T}) and Send remain above chance, confirming that their gains are grounded in acoustic content.

\begin{table*}[t]
  \centering
  \caption{Additional depth sweeps and auxiliary controls: (a)~Gemma-4~\cite{gemma4} 40k audio 8-window $r\!=\!16$ sweep and capacity controls, (b)~cross-model vision 8-layer placement across OOD5 and TX3, and (c)~Gemma-4 vision ID (A-OKVQA) vs.\ OOD5 / TX3 contrast.}
  \label{tab:supp-sweeps}
  \renewcommand{\arraystretch}{1.12}
  \scriptsize

  \subtab{(a) Gemma-4 Audio 8-Window Depth Sweep and Capacity Controls ($r\!=\!16$, 40k budget)}
  \setlength{\tabcolsep}{6.0pt}
  \begin{tabularx}{\textwidth}{lrcccL}
    \toprule
    Configuration & Params & A4 & FSD50K & MMAU & Observed Behavior \\
    \midrule
    \rowcolor{black!6}\dr{LoRA L4$\cdot$7 (s0)} & \dr{--} & \dr{19.0} & \dr{24.6} & \dr{28.5} & \dr{Diverges (loss $2.8 \to 19$)} \\
    \rowcolor{black!6}\dr{LoRA L10$\cdot$13 (s0)} & \dr{--} & \dr{23.4} & \dr{37.2} & \dr{67.3} & \dr{Minimal progress} \\
    \rowcolor{black!6}\dr{LoRA L16$\cdot$19 (3s)} & \dr{254k} & \dr{43.4} & \dr{63.5} & \dr{67.9} & \dr{Active transfer band} \\
    \rowcolor{black!6}\dr{LoRA L23$\cdot$26 (3s)} & \dr{319k} & \dr{40.5} & \dr{60.0} & \dr{67.5} & \dr{Active readout band} \\
    \rowcolor{black!6}\dr{LoRA L27$\cdot$30 (3s)} & \dr{--} & \dr{37.5}\drs{1.2} & \dr{53.8} & \dr{65.3} & \dr{Post-adapter taper} \\
    \rowcolor{black!6}\dr{LoRA L33$\cdot$36 / L39$\cdot$42 / L44$\cdot$47} & \dr{--} & \dr{21.9 / 21.7 / 19.7} & \dr{26.3--27.3} & \dr{66.6--67.4} & \dr{Stalls at chance} \\
    \rowcolor{black!6}\dr{Uni2 LoRA (L12$\cdot$36, 3s)} & \dr{254k} & \dr{21.2} & \dr{27.6} & \dr{67.1} & \dr{Uniform depth fails} \\
    \rowcolor{black!6}\dr{Two-Band LoRA (L16$\cdot$19 + L23$\cdot$26, 3s)} & \dr{573k} & \dr{45.6} & \dr{66.1} & \dr{66.9} & \dr{Larger unconstrained control} \\
    \midrule
    Send (L16$\cdot$19, $r\!=\!20$, 3s) & 307k & 46.9 & 65.6 & \textbf{69.0} & Parameter-matched sender-only control \\
    \textbf{Send (L16$\cdot$19) + Recv@23 (3s)} & \textbf{307k} & \textbf{49.2} & \textbf{68.6} & 68.5 & \textbf{Ours (two-stage repair)} \\
    \bottomrule
  \end{tabularx}

  \vspace{7pt}
  \subtab{(b) Cross-Model Vision 8-Layer Placement Comparison}
  \setlength{\tabcolsep}{4.5pt}
  \begin{tabularx}{\textwidth}{lYYYYYYYY}
    \toprule
     & \multicolumn{4}{c}{OOD5 (5-Benchmark Avg.)} & \multicolumn{4}{c}{TX3 (Scientific / Medical Avg.)} \\
    \cmidrule(lr){2-5}\cmidrule(lr){6-9}
    Backbone (Seeds) & Pre8 & Post8 & Both16 & Uni8 & Pre8 & Post8 & Both16 & Uni8 \\
    \midrule
    Gemma-4-12B~\cite{gemma4} (3s) & 53.9 & 63.0 & 62.3 & \textbf{63.2} & 35.0 & \textbf{39.5} & 38.9 & \textbf{39.5} \\
    NEO1.5-9B~\cite{neo2026} (3s / s0 TX3) & \textbf{63.0} & 62.1 & 62.2 & 62.4 & 37.0 & 38.1 & \textbf{38.5} & 38.4 \\
    SenseNova-U1.5~\cite{sensenova2026} (3s / s0 TX3) & \textbf{66.8} & 61.9 & 65.5 & 65.4 & \textbf{40.3} & 39.2 & 39.8 & 39.9 \\
    \bottomrule
  \end{tabularx}

  \vspace{7pt}
  \subtab{(c) Gemma-4 Vision In-Distribution (A-OKVQA) vs.\ OOD Generalization}
  \setlength{\tabcolsep}{4.5pt}
  \begin{tabularx}{\textwidth}{llYYYYc}
    \toprule
    Method (Layers) & Placement / Role & OOD5 ($\Delta$ vs.\ Base) & ID (A-OKVQA) & TX3 & Seeds \\
    \midrule
    \rowcolor{black!6}\dr{LoRA L16$\cdot$19} & \dr{In-adapter (ungated)} & \dr{61.4 (+9.6)} & \dr{85.3} & \dr{37.7} & \dr{3} \\
    \rowcolor{black!6}\dr{LoRA L27$\cdot$30} & \dr{Adapter-exit (ungated)} & \dr{62.5 (+10.7)} & \dr{84.3} & \dr{39.4} & \dr{3} \\
    \midrule
    Recv L16$\cdot$19 & In-adapter & 57.9 (+6.1) & \textbf{85.2} & 35.3 & 1 \\
    Gated LoRA L19$\cdot$22 & In-adapter & 51.4 ($-$0.4) & 82.1 & 32.8 & 3 \\
    Gated LoRA Mid8 & In-adapter & 56.1 (+4.3) & 80.7 & 33.8 & 2 \\
    Send Post8 (16k) & Post-adapter (sender) & 59.5 (+7.8) & 83.4 & -- & 3 \\
    \textbf{Recv Post8 (61k)} & \textbf{Post-adapter (receiver)} & \textbf{63.4 (+11.6)} & 84.7 & \textbf{39.9} & \textbf{3} \\
    Send+Recv (77k) & Post-adapter (sender+receiver) & 63.5 (+11.7) & 84.5 & -- & 1 \\
    \bottomrule
  \end{tabularx}
\end{table*}

\begin{table*}[t]
  \centering
  \caption{Routing and data-scaling ablations on Gemma-4~\cite{gemma4} vision: (a)~varying Recv's read source and write destination (L33$\cdot$36 with 15k params; Post8 with 61k params; \textbf{bold} marks the best score per depth block), and (b)~low-data scaling at L33$\cdot$36.}
  \label{tab:supp-abl}
  \renewcommand{\arraystretch}{1.14}
  \scriptsize
  \begin{minipage}[t]{0.55\textwidth}
    \subtab{(a) Source $\to$ Destination Routing Ablations}
    \setlength{\tabcolsep}{3.0pt}
    \begin{tabularx}{\linewidth}{@{}lYYYYY@{}}
      \toprule
      Variant (Src $\to$ Dst) & BLINK & CVB & MMStar & RWQA & 4-Avg \\
      \midrule
      \texttt{M $\to$ T} (L33$\cdot$36, 3s)   & \textbf{60.6} & \textbf{81.8} & 58.6 & 68.3 & 67.3 \\
      \texttt{T $\to$ T} (L33$\cdot$36, 3s)   & 60.5 & 81.5 & \textbf{58.7} & 69.7 & \textbf{67.6} \\
      \texttt{All $\to$ T} (L33$\cdot$36, 2s) & 60.2 & 81.1 & 58.4 & \textbf{70.3} & 67.5 \\
      \texttt{M $\to$ M} (L33$\cdot$36, 2s)   & 60.2 & 81.5 & 55.9 & 67.8 & 66.3 \\
      \midrule
      \texttt{M $\to$ T} (Post8, 3s)          & 60.1 & \textbf{82.1} & 61.6 & \textbf{71.9} & \textbf{68.9} \\
      \texttt{T $\to$ T} (Post8, 2s)          & \textbf{60.4} & 81.5 & \textbf{61.7} & 71.1 & 68.7 \\
      \bottomrule
    \end{tabularx}
  \end{minipage}\hfill
  \begin{minipage}[t]{0.42\textwidth}
    \subtab{(b) Low-Data Scaling (L33$\cdot$36, 4-Avg)}
    \setlength{\tabcolsep}{2.8pt}
    \begin{tabularx}{\linewidth}{@{}lYYYY@{}}
      \toprule
      Train Size & Recv & Gated & \dr{LoRA} & $\Delta_{\text{R}-\text{G}}$ \\
      \midrule
      $n\!=\!500$ (2s)  & \textbf{58.8} & 56.0 & \dr{58.0} & +2.8 \\
      $n\!=\!2000$ (2s) & \textbf{63.9} & 61.1 & \dr{63.1} & +2.8 \\
      $n\!=\!8000$ (3s) & \textbf{67.3} & 65.4 & \dr{67.1} & +1.9 \\
      \bottomrule
    \end{tabularx}
    \tabnote{\linewidth}{$\Delta_{\text{R}-\text{G}}$ denotes Recv (\texttt{M}$\to$\texttt{T}) minus Gated LoRA. Ungated LoRA is shown in gray for reference.}
  \end{minipage}
\end{table*}

\section{Cross-Model Re-Diagnosis on NEO1.5-9B}
\label{sec:supp-rediag}

Applying two-layer Recv (L33$\cdot$36) to NEO1.5-9B~\cite{neo2026} reproduces the receiver-repair pattern observed on Gemma-4~\cite{gemma4}.
Language-side RESISC45 class probes and the CV-Bench answer-probe ceiling (85--86\%) remain essentially unchanged while model accuracy improves, narrowing the item-weighted raw gap from 4.6 to 3.4 percentage points.
Likewise, the steepest rise in $\knock(L)$ stays fixed at layers 21--24, while post-adapter knockout accuracy $\knock(27)$ increases from 82.5\% to 86.0\%, consistent with improved utilization of already-transferred visual cues.

\section{Cross-Task Preservation and KL Ablation}
\label{sec:supp-pres}

\subhead{Cross-task drift vs.\ OOD vision transfer.}
Across all four vision models (\cref{tab:supp-pres}), ungated local and global baselines consistently perturb text-only MMLU-Pro~\cite{wang2024mmlupro} and cross-modal audio, whereas Recv preserves non-visual outputs bit-for-bit while transferring strongly to unseen scientific and medical VQA suites (MathVision~\cite{wang2024mathvision}, MedXpertQA-MM~\cite{zuo2025medxpertqa}, and PMC-VQA~\cite{zhang2023pmcvqa}).
Additional architecture checks confirm the same pattern: a 6-window depth sweep on VoRA-7B~\cite{wang2025vora} peaks strictly post-adapter (L24$\cdot$25) and surpasses Full FT on OOD5, while screening SAIL-7B localizes a middle-layer visual adapter (L16--19) whose near-saturated A-OKVQA baseline leaves local methods flat even as Full FT degrades OOD5.

\subhead{Global tuning fragility and joint training.}
Neither lowering learning rates nor mixing audio and vision data prevents collateral drift under shared-weight updates (\cref{tab:supp-pres-extra}(a)): higher-lr Full FT and All-Layer LoRA collapse on non-audio benchmarks even with joint data, while lower-lr Full FT and joint local LoRA still cause substantial drift on MMLU-Pro and CV-Bench.

\subhead{Free-form generation and shortcut controls.}
Aggregate accuracy can conceal severe behavioral drift.
On free-form GSM8K generation (\cref{tab:supp-pres-extra}(b); Gemma-4 is omitted as its base model hits the 320-token cap), Full FT and All-Layer LoRA rewrite nearly all completions and introduce frequent negative flips despite steady overall accuracy, and even ungated Post8 LoRA alters a large fraction of outputs.
In contrast, Recv maintains exact-match fidelity with zero negative flips.
Under blank-image controls (\cref{tab:supp-pres-extra}(c)), gains without real images remain small---and training directly on uniform gray images lags real-image Recv---indicating that visual input drives most of the improvement, though calibration may still contribute.

\subhead{Audio speech-token KL ablation.}
\cref{tab:supp-kl} disentangles module design from speech-token KL regularization on Gemma-4 audio.
Even without KL, Send+Recv clearly outperforms Gated LoRA on sound recognition with comparable or lower ASR error, whereas All-Layer LoRA collapses completely.
Adding KL improves Send+Recv on both sound recognition and ASR retention, surpassing both Gated LoRA and ungated LoRA (which drifts on non-audio CV-Bench).

\begin{table*}[t]
  \centering
  \caption{Cross-task preservation and OOD vision transfer after A-OKVQA 8k adaptation (seed 0). Unconstrained baselines (gray) drift on non-visual benchmarks, whereas Recv preserves them bit-for-bit ($\Delta \equiv 0$).}
  \label{tab:supp-pres}
  \setlength{\tabcolsep}{4.0pt}
  \renewcommand{\arraystretch}{1.12}
  \scriptsize
  \begin{tabularx}{\textwidth}{llYYYYYYc}
    \toprule
     & & Text-Only & \multicolumn{3}{c}{OOD Vision Transfer (TX3)} & \multicolumn{2}{c}{Audio (Gemma-4)} & \\
    \cmidrule(lr){3-3}\cmidrule(lr){4-6}\cmidrule(lr){7-8}
    Backbone & Method (Params) & MMLU-Pro & MathVis. & MedXp. & PMC-VQA & MMAU ($\uparrow$) & ja CER ($\downarrow$) & Pres. \\
    \midrule
      & Base & 46.8 & 22.3 & 26.5 & 50.8 & 67.3 & 17.9 & -- \\
      \rowcolor{black!6}\cellcolor{white} & \dr{Full FT (12B)} & \dr{54.7} & \multicolumn{3}{c}{\dr{TX3 avg: 39.6}} & \dr{64.5} & \dr{46.9} & \dr{Drift} \\
      \rowcolor{black!6}\cellcolor{white} & \dr{All-Layer LoRA (66M)} & \dr{32.4} & \multicolumn{3}{c}{\dr{TX3 avg: 39.2}} & \dr{43.1} & \dr{200.0} & \dr{Collapse} \\
      \rowcolor{black!6}\cellcolor{white} & \dr{Uni8 LoRA (63k)} & \dr{52.3} & \multicolumn{3}{c}{\dr{TX3 avg: 38.9}} & \dr{65.0} & \dr{--} & \dr{Drift} \\
      \rowcolor{black!6}\cellcolor{white} & \dr{Post8 LoRA (63k)} & \dr{54.1} & \dr{30.9} & \dr{29.8} & \dr{57.9} & \dr{66.2} & \dr{23.3} & \dr{Drift} \\
      & Gated LoRA (63k) & 46.8 & 26.6 & 28.4 & 55.9 & 67.3 & 17.9 & Bitwise \\
    \multirow{-7}{*}{Gemma-4-12B~\cite{gemma4}}
      & \textbf{Recv (61k)} & \textbf{46.8} & \textbf{31.1} & \textbf{29.6} & \textbf{57.5} & \textbf{67.3} & \textbf{17.9} & \textbf{Bitwise} \\
    \midrule
      & Base & 43.4 & 35.9 & 24.0 & 46.3 & -- & -- & -- \\
      \rowcolor{black!6}\cellcolor{white} & \dr{Full FT (10B)} & \dr{50.9} & \multicolumn{3}{c}{\dr{TX3 avg: 37.8}} & \dr{--} & \dr{--} & \dr{Drift} \\
      \rowcolor{black!6}\cellcolor{white} & \dr{All-Layer LoRA (51M)} & \dr{49.7} & \multicolumn{3}{c}{\dr{--}} & \dr{--} & \dr{--} & \dr{Drift} \\
      \rowcolor{black!6}\cellcolor{white} & \dr{Uni8 LoRA (66k)} & \dr{49.2} & \multicolumn{3}{c}{\dr{TX3 avg: 38.4}} & \dr{--} & \dr{--} & \dr{Drift} \\
      \rowcolor{black!6}\cellcolor{white} & \dr{Post8 LoRA (66k)} & \dr{48.6} & \dr{37.5} & \dr{23.2} & \dr{53.7} & \dr{--} & \dr{--} & \dr{Drift} \\
      & Gated LoRA (66k) & 43.4 & 36.7 & \textbf{24.1} & 49.4 & -- & -- & Bitwise \\
    \multirow{-7}{*}{NEO1.5-9B~\cite{neo2026}}
      & \textbf{Recv (66k)} & \textbf{43.4} & \textbf{36.8} & 23.9 & \textbf{52.1} & -- & -- & \textbf{Bitwise} \\
    \midrule
      & Base & 26.6 & 30.4 & 23.9 & 46.2 & -- & -- & -- \\
      \rowcolor{black!6}\cellcolor{white} & \dr{Full FT (9.4B)} & \dr{44.8} & \multicolumn{3}{c}{\dr{TX3 avg: 38.3}} & \dr{--} & \dr{--} & \dr{Drift} \\
      \rowcolor{black!6}\cellcolor{white} & \dr{All-Layer LoRA (51M)} & \dr{47.5} & \multicolumn{3}{c}{\dr{--}} & \dr{--} & \dr{--} & \dr{Drift} \\
      \rowcolor{black!6}\cellcolor{white} & \dr{Uni8 LoRA (66k)} & \dr{43.1} & \multicolumn{3}{c}{\dr{TX3 avg: 39.9}} & \dr{--} & \dr{--} & \dr{Drift} \\
      \rowcolor{black!6}\cellcolor{white} & \dr{Post8 LoRA (66k)} & \dr{43.8} & \dr{33.4} & \dr{23.9} & \dr{60.2} & \dr{--} & \dr{--} & \dr{Drift} \\
      & Gated LoRA (66k) & 26.6 & \textbf{32.6} & \textbf{24.1} & 55.0 & -- & -- & Bitwise \\
    \multirow{-7}{*}{SenseNova-U1.5~\cite{sensenova2026}}
      & \textbf{Recv (66k)} & \textbf{26.6} & 31.9 & 23.5 & \textbf{56.0} & -- & -- & \textbf{Bitwise} \\
    \midrule
      & Base & 22.7 & \multicolumn{3}{c}{TX3 avg: 23.8} & -- & -- & -- \\
      \rowcolor{black!6}\cellcolor{white} & \dr{Full FT (7.6B, 3s)} & \dr{25.2} & \multicolumn{3}{c}{\dr{OOD5: 44.4\drs{0.5}$^\dagger$}} & \dr{--} & \dr{--} & \dr{Drift} \\
      \rowcolor{black!6}\cellcolor{white} & \dr{Post8 LoRA (57k)} & \dr{25.1} & \multicolumn{3}{c}{\dr{TX3 avg: 26.2}} & \dr{--} & \dr{--} & \dr{Drift} \\
      & Gated LoRA (57k) & 22.7 & \multicolumn{3}{c}{TX3 avg: 25.7} & -- & -- & Bitwise \\
    \multirow{-5}{*}{VoRA-7B~\cite{wang2025vora}}
      & \textbf{Recv (57k)} & \textbf{22.7} & \multicolumn{3}{c}{\textbf{TX3 avg: 26.2}} & -- & -- & \textbf{Bitwise} \\
    \bottomrule
  \end{tabularx}
  \tabnote{\textwidth}{TX3 averages MathVision, MedXpertQA-MM, and PMC-VQA. Gemma-4 audio metrics (MMAU / FLEURS ja CER) are bitwise identical under Recv and Gated LoRA. $^\dagger$For VoRA-7B Full FT, OOD5 is reported instead of TX3.}
\end{table*}

\begin{table*}[t]
  \centering
  \caption{Additional preservation and shortcut controls: (a)~non-audio preservation after Gemma-4~\cite{gemma4} audio and joint audio--vision tuning, (b)~free-form GSM8K output stability after vision tuning ($n\!=\!250$, greedy), and (c)~blank-image controls across four models.}
  \label{tab:supp-pres-extra}
  \renewcommand{\arraystretch}{1.12}
  \scriptsize

  \subtab{(a) Non-Audio Preservation After Gemma-4 Audio and Joint Audio--Vision Tuning}
  \setlength{\tabcolsep}{4.5pt}
  \begin{tabularx}{\textwidth}{lrYYYY}
    \toprule
    Adaptation Configuration & Params & MMLU-Pro (T) & $\Delta$T & CV-Bench (V) & $\Delta$V \\
    \midrule
    Base & -- & 46.8 & -- & 74.5 & -- \\
    \rowcolor{black!6}\dr{Full FT ($\text{lr}\!=\!5\!\times\!10^{-7}$, 1s)} & \dr{12B} & \dr{50.1} & \dr{+3.3} & \dr{82.4} & \dr{+7.9} \\
    \rowcolor{black!6}\dr{Full FT ($\text{lr}\!=\!10^{-6}$, 3s)} & \dr{12B} & \dr{53.7} & \dr{+6.9} & \dr{84.0} & \dr{+9.5} \\
    \rowcolor{black!6}\dr{Full FT ($\text{lr}\!=\!2\!\times\!10^{-6}$, 1s)} & \dr{12B} & \dr{31.1} & \dr{$-$15.7} & \dr{60.7} & \dr{$-$13.8} \\
    \rowcolor{black!6}\dr{Full FT ($\text{lr}\!=\!3\!\times\!10^{-6}$, 1s)} & \dr{12B} & \dr{13.1} & \dr{$-$33.7} & \dr{42.3} & \dr{$-$32.2} \\
    \rowcolor{black!6}\dr{All-Layer LoRA (8k, no KL)} & \dr{66M} & \dr{12.9} & \dr{$-$33.9} & \dr{42.2} & \dr{$-$32.3} \\
    \rowcolor{black!6}\dr{All-Layer LoRA (with KL)} & \dr{66M} & \dr{52.6} & \dr{+5.8} & \dr{82.0} & \dr{+7.5} \\
    \rowcolor{black!6}\dr{Joint A+V All-Layer LoRA (no KL)} & \dr{66M} & \dr{12.9} & \dr{$-$33.9} & \dr{42.2} & \dr{$-$32.3} \\
    \rowcolor{black!6}\dr{Joint A+V All-Layer LoRA (with KL)} & \dr{66M} & \dr{39.9} & \dr{$-$6.9} & \dr{57.8} & \dr{$-$16.7} \\
    \rowcolor{black!6}\dr{Joint A+V Local LoRA (L16$\cdot$19 + Post8)} & \dr{--} & \dr{53.9} & \dr{+7.1} & \dr{83.2} & \dr{+8.7} \\
    \rowcolor{black!6}\dr{Uni2 LoRA ($r\!=\!1$)} & \dr{16k} & \dr{43.6} & \dr{$-$3.2} & \dr{71.1} & \dr{$-$3.4} \\
    \midrule
    \textbf{Send / Recv / Send+Recv@23 (Ours)} & \textbf{246k--307k} & \textbf{46.8} & \textbf{0.0} & \textbf{74.5} & \textbf{0.0} \\
    \bottomrule
  \end{tabularx}

  \vspace{7pt}
  \subtab{(b) Free-Form GSM8K Output Stability After Vision Tuning ($n\!=\!250$, greedy)}
  \setlength{\tabcolsep}{4.0pt}
  \begin{tabularx}{\textwidth}{lrYYYYYY}
    \toprule
     & & \multicolumn{3}{c}{NEO1.5-9B (Base Acc.: 76.8)} & \multicolumn{3}{c}{SenseNova-U1.5 (Base Acc.: 86.8)} \\
    \cmidrule(lr){3-5}\cmidrule(lr){6-8}
    Method & Params & Acc. & Exact Match & Neg.\ Flip & Acc. & Exact Match & Neg.\ Flip \\
    \midrule
    \rowcolor{black!6}\dr{Post8 LoRA (ungated, 2s)} & \dr{66k} & \dr{78.2} & \dr{68.6} & \dr{1.6} & \dr{85.4} & \dr{50.2} & \dr{3.2} \\
    \rowcolor{black!6}\dr{All-Layer LoRA} & \dr{51M} & \dr{79.2} & \dr{11.2} & \dr{6.0} & \dr{83.2} & \dr{2.0} & \dr{10.0} \\
    \rowcolor{black!6}\dr{Full FT} & \dr{9.4B--10B} & \dr{78.0} & \dr{10.4} & \dr{8.4} & \dr{87.2} & \dr{2.4} & \dr{4.4} \\
    \midrule
    \textbf{Recv (bitwise, Ours)} & \textbf{66k} & \textbf{76.8} & \textbf{100.0} & \textbf{0.0} & \textbf{86.8} & \textbf{100.0} & \textbf{0.0} \\
    \bottomrule
  \end{tabularx}

  \vspace{7pt}
  \subtab{(c) Blank-Image Controls (Average Accuracy Under Uniform Gray Inputs)}
  \setlength{\tabcolsep}{4.5pt}
  \begin{tabularx}{\textwidth}{lYYYY}
    \toprule
    Backbone (Evaluation Scope) & Base & \dr{Post8 LoRA} & Gated LoRA & Recv \\
    \midrule
    Gemma-4-12B~\cite{gemma4} (5-bench blank) & 31.6 & \dr{34.3 {\tiny(+2.7)}} & -- & 60.3$^\ddagger$ \\
    NEO1.5-9B~\cite{neo2026} (4-bench blank) & 37.4 & \dr{39.2 {\tiny(+1.8)}} & -- & 39.6 {\tiny(L33$\cdot$36)} \\
    SenseNova-U1.5~\cite{sensenova2026} (L31--38 / MMMU) & 31.6 / 20.7 & \dr{34.5 / 28.9} & 32.2 / 21.3 & 33.1 / 24.1 \\
    VoRA-7B~\cite{wang2025vora} (CV-Bench blank) & 38.8 & \dr{38.6} & 40.3 & 39.4 \\
    \bottomrule
  \end{tabularx}
  \tabnote{\textwidth}{$^\ddagger$Training Post8 Recv directly on uniform gray images reaches 60.3\% clean average vs.\ 63.4\% for real-image Recv ($-$3.1 gap).}
\end{table*}

\begin{table*}[t]
  \centering
  \caption{Audio speech-token KL ablation on Gemma-4-12B-it~\cite{gemma4} (40k budget, mean over three seeds except 1-seed All-Layer LoRA no-KL and 2-seed LoRA no-KL FLEURS). Unconstrained baselines (gray) drift on non-audio inputs; \textbf{bold} marks the best bitwise-preserving score per column.}
  \label{tab:supp-kl}
  \setlength{\tabcolsep}{4.5pt}
  \renewcommand{\arraystretch}{1.12}
  \scriptsize
  \begin{tabularx}{\textwidth}{lcYYYYYY}
    \toprule
     & & \multicolumn{2}{c}{Sound Recognition ($\uparrow$)} & \multicolumn{4}{c}{FLEURS ASR Preservation ($\downarrow$)} \\
    \cmidrule(lr){3-4}\cmidrule(lr){5-8}
    Method (40k) & KL & Avg.\ (A4) & MMAU & ja$\to$en (/300) & ja CER & en WER & de WER \\
    \midrule
    \rowcolor{black!6}\dr{All-Layer LoRA (3s)} & \dr{\checkmark} & \dr{29.5}\drs{14.2} & \dr{55.1} & \dr{204.0} & \dr{85.8} & \dr{67.2} & \dr{75.0} \\
    \rowcolor{black!6}\dr{All-Layer LoRA (1s)} & \dr{--} & \dr{19.5} & \dr{39.5} & \dr{0$^\dagger$} & \dr{329.6} & \dr{100.0} & \dr{100.0} \\
    \rowcolor{black!6}\dr{LoRA (3s)} & \dr{\checkmark} & \dr{43.4}\drs{0.3} & \dr{67.9} & \dr{17.0} & \dr{22.9} & \dr{7.0} & \dr{12.8} \\
    \rowcolor{black!6}\dr{LoRA (3s / 2s FL)} & \dr{--} & \dr{43.5}\drs{0.5} & \dr{67.5} & \dr{14.5} & \dr{21.0} & \dr{7.1} & \dr{12.9} \\
    \midrule
    Gated LoRA (3s / 1s FL) & \checkmark & 38.1\sd{0.1} & 66.8 & 25.0 & 28.1 & \textbf{7.0} & \textbf{10.1} \\
    Gated LoRA (3s) & -- & 38.2\sd{0.5} & 67.1 & 46.0 & 49.5 & 9.3 & 15.3 \\
    \midrule
    \textbf{Send+Recv (3s)} & \checkmark & \textbf{49.2}\sd{1.8} & \textbf{68.5} & \textbf{16.3} & \textbf{21.7} & 7.2 & 11.3 \\
    Send+Recv (3s) & -- & 47.0\sd{1.1} & 68.0 & 49.7 & 50.1 & 9.2 & 12.6 \\
    \bottomrule
  \end{tabularx}
  \tabnote{\textwidth}{$^\dagger$Degenerate output across all languages (CV-Bench collapses to 42.2\%). Ungated LoRA without KL drifts on non-audio CV-Bench (75.5--78.0\% vs.\ 74.5\% base).}
\end{table*}

\section{Zero-Shot Audio--Vision Repair Composition}
\label{sec:supp-compose}

Mounting independently trained audio ($A$: Send L16$\cdot$19 + Recv@23) and vision ($V$: Post8 Recv) repair modules simultaneously on Gemma-4 tests modular coexistence without joint training (\cref{tab:supp-compose}).
On single-modality inputs, the composed model ($AV$) matches each standalone module bit-for-bit ($\max|\Delta\text{logit}|\!=\!0$).
On mixed audio--image inputs, however, causal attention makes token order decisive.
Placing the image first (\texttt{img}$\to$\texttt{aud}) shifts audio states at layers 16 and 19 out of Send's training distribution, attenuating audio gains even for $A$ alone.
Conversely, placing audio first (\texttt{aud}$\to$\texttt{img}) keeps Send's input states invariant, enabling non-destructive composition across both single-cue and joint $2\times 2$ reasoning tasks.

\begin{table*}[t]
  \centering
  \caption{Zero-shot composition of independently trained Audio ($A$) and Vision ($V$) repair modules on Gemma-4-12B-it~\cite{gemma4} (3-seed mean with subscript SD). Single-modality bypass is bitwise exact ($\max|\Delta\text{logit}|\!=\!0$) across all seeds; \textbf{bold} marks the best score per column under \texttt{aud}$\to$\texttt{img}.}
  \label{tab:supp-compose}
  \setlength{\tabcolsep}{3.0pt}
  \renewcommand{\arraystretch}{1.14}
  \scriptsize
  \begin{tabularx}{\textwidth}{@{}llYYYYYYYYY@{}}
    \toprule
     & & \multicolumn{3}{c}{Audio Tasks} & \multicolumn{4}{c}{Vision Tasks} & \multicolumn{2}{c}{Joint ($2\times 2$)} \\
    \cmidrule(lr){3-5}\cmidrule(lr){6-9}\cmidrule(lr){10-11}
    Order & Config & aud & aud+img & swap+img & img & img+aud & cvb & cvb+aud & Joint & Swap \\
    \midrule
    \multirow{4}{*}{\texttt{img}$\to$\texttt{aud}}
      & Base            & 26.5 & 25.8 & 25.0 & 82.0 & 88.2 & 73.0 & 80.8 & 52.2 & 50.6 \\
      & $A$ only        & 66.8\sd{3.4} & 31.0\sd{2.0} & 25.0\sd{0.5} & 82.0\sd{0.0} & 87.8\sd{0.2} & 73.0\sd{0.0} & 80.3\sd{0.2} & 53.3\sd{0.6} & 49.5\sd{0.8} \\
      & $V$ only        & 26.5\sd{0.0} & 27.9\sd{0.1} & 23.7\sd{0.4} & 86.8\sd{0.4} & 87.5\sd{0.2} & 79.7\sd{0.2} & 80.1\sd{0.8} & 48.8\sd{0.9} & 47.8\sd{0.4} \\
      & $AV$ (composed) & 66.8\sd{3.4} & 31.2\sd{1.6} & 26.5\sd{1.1} & 86.8\sd{0.4} & 87.3\sd{0.2} & 79.7\sd{0.2} & 80.1\sd{0.4} & 52.0\sd{1.6} & 48.7\sd{0.9} \\
    \midrule
    \multirow{4}{*}{\texttt{aud}$\to$\texttt{img}}
      & Base            & -- & 26.5 & 26.2 & -- & 83.6 & -- & 76.8 & 48.2 & 48.0 \\
      & $A$ only        & -- & 49.9\sd{2.8} & 26.0\sd{0.4} & -- & 84.6\sd{0.3} & -- & 76.3\sd{2.4} & \textbf{57.9}\sd{1.0} & 48.0\sd{0.7} \\
      & $V$ only (s0)   & -- & 28.0 & 26.2 & -- & \textbf{85.6} & -- & \textbf{78.4} & 47.8 & 47.6 \\
      & \textbf{$AV$ (composed)} & -- & \textbf{53.6}\sd{1.2} & 26.4\sd{1.0} & -- & 85.4\sd{1.1} & -- & 77.8\sd{1.5} & 57.5\sd{0.6} & 46.2\sd{1.6} \\
    \bottomrule
  \end{tabularx}
\end{table*}

\fi

\end{document}